# Accurate Structural Parameter Measurement of Railway Catenary Cantilever Devices via 3-D Point-Cloud Segmentation and Axis Refinement

Yongkang Pi, Hui Wang, *Member, IEEE*, Yang Song, *Senior Member, IEEE*, Yinxiang Sun, Tao Xu, Ning Ma, Haonan Yang, *Member, IEEE*, Zhigang Liu, *Fellow, IEEE*

***Abstract*—Accurate measurement of the structural parameters of railway catenary cantilever-support devices is essential to ensure safe, reliable railway operations. This article proposes an integrated framework for 3-D point-cloud semantic segmentation and structural parameter measurement of catenary cantilever-support devices. First, a Hypergraph and Cross-Scan Network (HGCSNet) is developed by integrating dual-domain hypergraph modeling with multi-directional Cross-Scan Mamba-2 (CSM2) to achieve accurate component-level semantic segmentation. Specifically, the dual-domain hypergraphs capture high-order spatial and feature-space relationships to distinguish slender and intersecting components with similar local geometries, while CSM2 models long-range dependencies to enhance point-wise semantic segmentation. Subsequently, based on the predicted semantic labels, the original 3-D coordinates of the horizontal cantilever, inclined cantilever, registration tube, and locator are extracted. Finally, the component axes are initially estimated using random sample consensus and principal component analysis, and subsequently refined through a proposed inlier-consistency axis refinement (ICAR) method. Based on the refined axes, the structural angular parameters of the catenary cantilever-support devices are calculated. Experimental results demonstrate that HGCSNet achieves a mean intersection over union (mIoU) of 97.69% on the test set, outperforming the best-performing existing method by 1.65 percentage points. Furthermore, the proposed method achieves mean absolute errors (MAEs) of 0.0099°, 0.0368°, and 0.0795° across the three evaluated structural angular parameters. These results demonstrate the effectiveness of the proposed framework for accurate, automated measurement of structural parameters for railway catenary cantilever-support devices.**

***Index Terms*—Railway catenary cantilever-support device, 3-D point cloud, semantic segmentation, dual-domain hypergraph modeling, Mamba-2, structural parameter measurement.**

## I. INTRODUCTION

The railway catenary is a key part of the traction power supply system of high-speed railways, and its structural condition affects current collection quality and operational safety [1], [2]. The cantilever assembly supports and positions the contact wire using horizontal cantilevers, inclined cantilevers, registration tubes, locators, and connecting components. Their relative orientations, represented by the horizontal–inclined cantilever angle ($\theta_{HI}$), the inclined cantilever–registration tube angle ($\theta_{IR}$), and the locator inclination angle ($\alpha$), are important geometric indicators for structural assessment. Automated measurement requires accurate component identification and 3-D component-axis estimation. However, slender members, spatial intersections, partial occlusion, and nonuniform sampling density make this task challenging.

Image-based techniques have been used for catenary geometry measurement. Liu et al. [3] measured contact-wire height and stagger by mapping laser-spot image coordinates to the world coordinate system. Zhan et al. [4] developed a vibration-compensated binocular vision system, while Yang et al. [5] estimated locator slope using monocular vision and deep representations. Although these methods enable noncontact measurement of specific parameters, their reliance on visible features and calibrated imaging geometry can limit 3-D reconstruction of intersecting cantilever members under partial occlusion. Point-cloud methods provide direct access to 3-D geometry. Han et al. [6] segmented cantilevers using supervoxel clustering and an improved slope-constrained locally convex connected-patch method. Chen et al. [7] developed a deep learning-based component recognition method using mobile 2-D LiDAR, while Tu et al. [8] investigated LiDAR point-cloud recognition and visualization for overhead contact inspection. However, separating slender members with similar local geometry and extracting component-wise point sets for axis estimation remain challenging. Liu et al. [9] proposed an integrated point-cloud measurement pipeline based on 3-D convolutional neural networks and improved projection-based random sample consensus (RANSAC), combining component segmentation, detection-plane extraction, and backbone-axis estimation for multi-cantilever structures. The effects of catenary geometry deviations on pantograph–catenary interaction [10] further underscore the need for accurate measurement.

Recent intelligent railway inspection studies have addressed component detection, infrastructure inventory, and defect recognition. Duan et al. [11] proposed a Mamba-based anchor-

Yongkang Pi, Hui Wang, Tao Xu, Ning Ma, Haonan Yang, and Zhigang Liu are with the School of Electrical Engineering, Southwest Jiaotong University, Chengdu, China (e-mail: piyongkang@my.swjtu.edu.cn; wanghui163@my.swjtu.edu.cn; xt991025@163.com; mn328898782@163.com; hut19960710@163.com; liuzg@swjtu.cn).

Yang Song, Yinxiang Sun is the Leeds-SWJTU Joint School, Southwest Jiaotong University, Chengdu 611756, China (e-mail: y.song_ac@hotmail.com; pqvx6443@leeds.ac.uk).

free detector for catenary support components, while Marciniak et al. [12] incorporated domain knowledge into machine learning-based inspection. Ton and Akster [13] investigated large-scale railway asset detection using mobile laser scanning, although its reported localization accuracy remained insufficient for engineering applications. Tang et al. [14] detected missing railway components using a cascade region-based method, and Qin et al. [15] reviewed machine learning-based catenary inspection. Other approaches include spiking neural networks for UAV-based support structure detection [16], hybrid spiking-visual-language inspection [17], semantic-guided diffusion for catenary defect detection [18], and energy-efficient spiking Transformer-based anomaly detection [19]. These methods mainly address component localization, asset inventory, or defect identification rather than fine-grained point-wise segmentation and axis estimation of individual cantilever members. A measurement-oriented framework linking component recognition with 3-D geometric estimation is therefore needed [20],[21],[22].

For point-cloud-based component recognition, semantic segmentation has progressed from local geometric learning to contextual and relational modeling. PointNet++ [23] uses hierarchical neighborhood aggregation, DGCNN [24] dynamically captures local point relationships, KPConv [25] performs kernel-point convolution, and RandLA-Net [26] improves large-scale efficiency through random sampling and local feature aggregation. Point Transformer [27] and Point Transformer V2 [28] enhance contextual representation. Other methods include PointNeXt [29], Stratified Transformer [30], Point Transformer v3 [31], and DeepLA-Net [32]. Despite these advances, slender cantilever members often exhibit similar local geometry. Neighborhoods near intersections and connections may provide insufficient discriminative cues, causing ambiguity between adjacent components. Effective modeling of point relationships beyond local neighborhoods is therefore required.

State-space models and relational modeling provide two complementary capabilities for point-cloud representation. PointMamba [33], Point Cloud Mamba [34], Pamba [35], and CloudMamba [36] introduce sequence-based state-space models to capture long-range contextual dependencies. Meanwhile, hypergraph modeling, as explored by HGPAT [37], represents higher-order relationships by connecting multiple points within a hyperedge; EDGCNet [38] further investigates relational feature learning through dynamic hyperbolic graph convolution and dual squeeze-and-attention. At the architectural level, Mamba [39] introduces selective state-space modeling with linear-time sequence processing, Mamba-2 [40] develops a structured state-space duality formulation, and VMamba [41] demonstrates multi-directional cross-scan modeling. For geometrically similar cantilever components, long-range context provides broader cues for distinguishing members with similar local geometry, whereas hypergraphs capture higher-order relationships among multiple points. Combining spatial-domain and feature-domain hypergraphs with multi-directional Cross-Scan Mamba-2 remains insufficiently explored for this task. This motivates the Hypergraph and Cross-Scan Network (HGCSNet), which jointly models higher-order point relationships and long-range contextual dependencies.

Accurate semantic segmentation does not guarantee reliable component-axis estimation. Misclassified or missing points near boundaries and connections can distort extracted point sets, while partial occlusion and nonuniform sampling can bias principal component analysis (PCA)-based axis estimation. RANSAC provides robust initial inlier selection, but residual off-axis points may remain in its consensus set and bias the fitted axis.

To address this issue, this article combines RANSAC and PCA (RANSAC-PCA) for initial component-axis estimation and proposes an inlier-consistency axis refinement (ICAR) method. Using the initial axis as a geometric reference, ICAR performs one additional distance-based inlier-selection operation followed by a single PCA update. This refinement is applied independently to the four target components before calculating the three structural angles.

The main contributions of this article are summarized as follows:

1) A point-cloud semantic segmentation network, termed HGCSNet, is developed. It combines spatial-domain and feature-domain hypergraph modeling with multi-directional Cross-Scan Mamba-2 to capture higher-order point relationships and long-range context, improving the recognition of geometrically similar catenary cantilever components.

2) A semantic-segmentation-driven geometric measure-ment pipeline is established. RANSAC-PCA estimates the initial component axes, while ICAR performs one additional inlier-selection operation and PCA update for each target component, enabling automatic calculation of $\theta_{HI}$, $\theta_{IR}$, and $\alpha$.

3) The proposed method is evaluated on 3000 point-cloud samples, including 2000 training, 550 validation, and 450 independent test samples. HGCSNet achieves a test-set mean intersection over union (mIoU) of 97.69%, exceeding Point Transformer V3 and Point Cloud Mamba by 1.65 and 1.87 percentage points, respectively. For structural parameter measurement, RANSAC-PCA+ICAR achieves mean absolute errors (MAEs) of 0.0099°, 0.0368°, and 0.0795° for θ_HI, θ_IR, and $\alpha$, respectively. The MAE of $\alpha$ is reduced by 51.64% compared with full-point-set PCA.

# II. METHOD

## *A. Overall Framework*

This article presents a point-cloud-based framework for structural angle measurement of railway catenary cantilever-support devices, comprising semantic segmentation and geometric parameter estimation, as illustrated in Fig. 1. First, HGCSNet extracts local geometric features from the input point cloud and models feature associations across different spatial locations. Multi-scale feature fusion and decoding are then performed to obtain point-wise semantic predictions.

Subsequently, target components are extracted from the original point cloud according to the predicted labels. RANSAC-PCA is employed to estimate the initial component axes, which are further refined using the ICAR method. Finally, the refined axes are used to calculate the angle between the horizontal and inclined cantilevers ($\theta_{HI}$), the angle between the inclined cantilever and the registration tube ($\theta_{IR}$), and the locator inclination angle ($\alpha$).

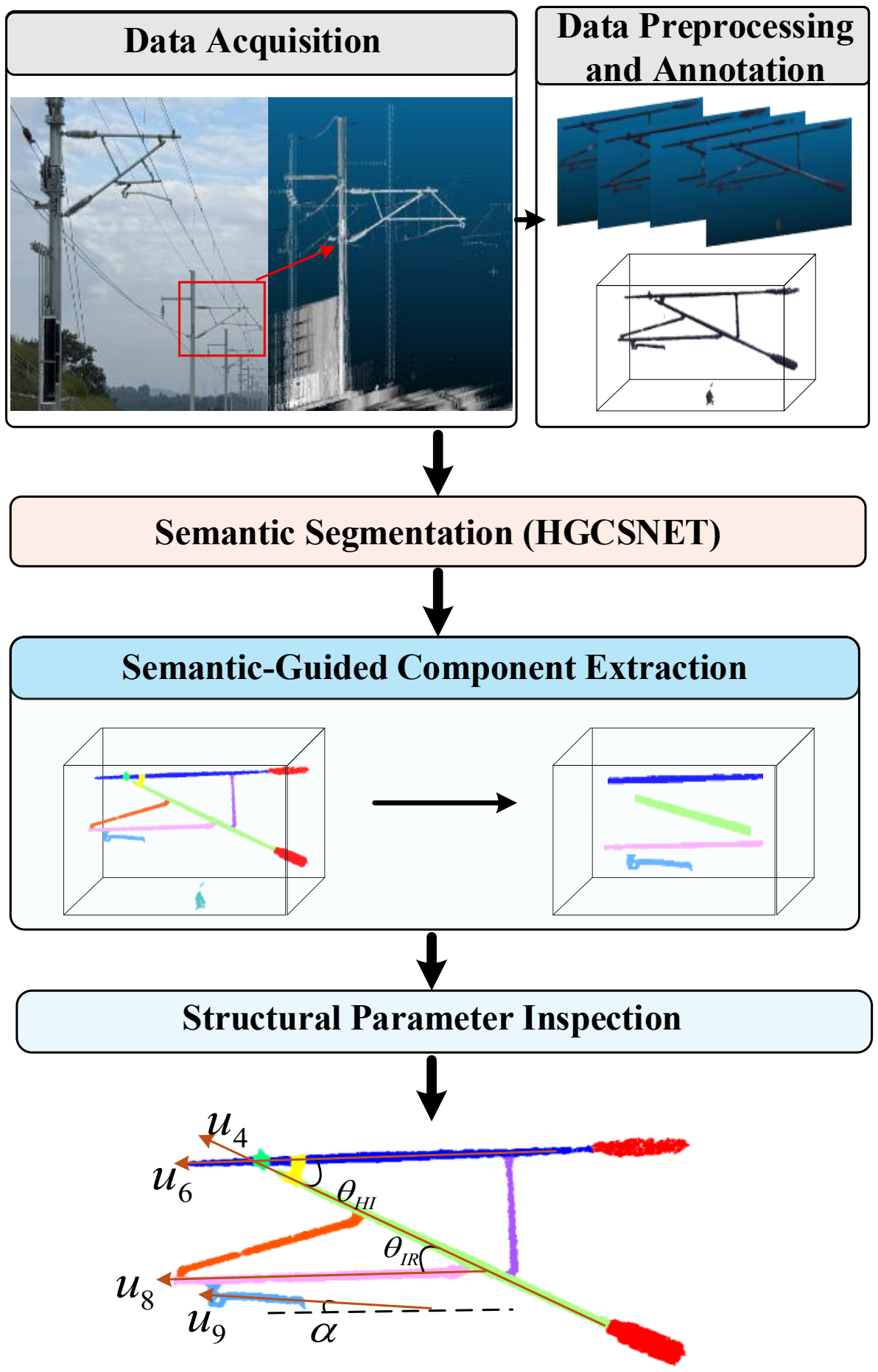

**Fig. 1.** Overall framework of the proposed point-cloud-based structural parameter measurement method for railway catenary cantilever-support devices

Let the input point cloud contain N points. Its 3-D coordinate matrix and non-positional geometric feature matrix are defined as

$$
\begin{aligned}
P &= [p_1^T, p_2^T, \ldots, p_N^T]^T \in \mathbb{R}^{N \times 3} \\
F &= [f_1^T, f_2^T, \ldots, f_N^T]^T \in \mathbb{R}^{N \times 7}
\end{aligned} \tag{1}
$$

where $N$ denotes the number of points, $P_i = [x_i, y_i, z_i]^T$ represents the 3-D coordinates of the $i$-th point, and $f_i$ denotes its seven-dimensional geometric feature vector, comprising height, a 3-D normal vector, linearity, planarity, and curvature. Each row of $P$ and $F$ corresponds to the same point, preserving their point-wise correspondence.

The point cloud is divided into ten semantic classes (C0–C9): background, cantilever insulator, double-ear sleeve, messenger-wire support base, horizontal cantilever, cantilever support, inclined cantilever, registration-tube support, registration tube, and locator, respectively. HGCSNet outputs a ten-dimensional logit vector for each point, and the predicted class is determined by the maximum logit. The predicted labels retain their correspondence with the original points, enabling the geometric measurement module to directly extract the 3-D coordinates of the target components from $P$. Specifically, the four target components are the horizontal cantilever (C4), inclined cantilever (C6), registration tube (C8), and locator (C9).

## *B. Local Geometric Feature Extraction*

As shown in Fig. 2, HGCSNet consists of a four-stage encoder, a multiscale decoder, and a point-wise classification head. The encoder progressively reduces the point-cloud resolution through local feature aggregation, with dual-domain Hypergraph and Cross-Scan Mamba-2 modules (HGCSM2) introduced in the last two stages. The decoder fuses multiscale features and progressively restores the resolution to generate predictions for ten semantic classes. The point counts in Fig. 2 indicate the representative points retained after farthest point sampling (FPS), rather than the numbers of points in local neighborhoods.

At the initial stage, 24 nearest neighbors are constructed for each center point based on Euclidean distance. The relative coordinates and corresponding seven-dimensional geometric features are concatenated and mapped to obtain the initial neighborhood features:

$$
h_i^{(0)} = BN\left(max_{j \in \mathcal{N}_{24}(i)} \phi_f\left([p_j - p_i; f_j]\right)\right) \tag{2}
$$

where $\mathcal{N}_{24}(i)$ denotes the 24-neighbor index set, and $\phi_f$ represents the shared feature mapping. The resulting 10-D input is mapped to a 64-D feature through neighborhood max pooling and batch normalization $BN$.

In parallel, a positional encoding branch uses only relative coordinates as input. For the $s$-th stage, the positional encoding is defined as

$$
e_i^{(s)} = BN_p^{(s)}\left(W_p^{(s)}\left[max_{j \in \mathcal{N}_{24}^{(s)}(i)} \phi_p^{(s)}\left(p_j^{(s)} - p_i^{(s)}\right)\right]\right) \tag{3}
$$

The point-wise mappings follow $3 \rightarrow 8 \rightarrow 16 \rightarrow 32$, followed by neighborhood max pooling and projection to the stage-specific channel dimension $C_s$. The positional encoding modules are independently parameterized across stages.

Let $H_s$ and $E_s$ denote the input feature and positional encoding matrices of the $s$-th residual local feature extraction (ResLFE) block, respectively. Stage 0 uses the features obtained from (2) and positional encoding from (3), whereas Stages 1–3 receive features through cross-scale propagation. The input features are first passed through an independent pre-activation feed-forward network (FFN) with a residual connection:

$$
X_s^{(0)} = H_s + \mathcal{D}_{\text{pre}}^{(s)}\left(FFN_{\text{pre}}^{(s)}(H_s)\right) \tag{4}
$$

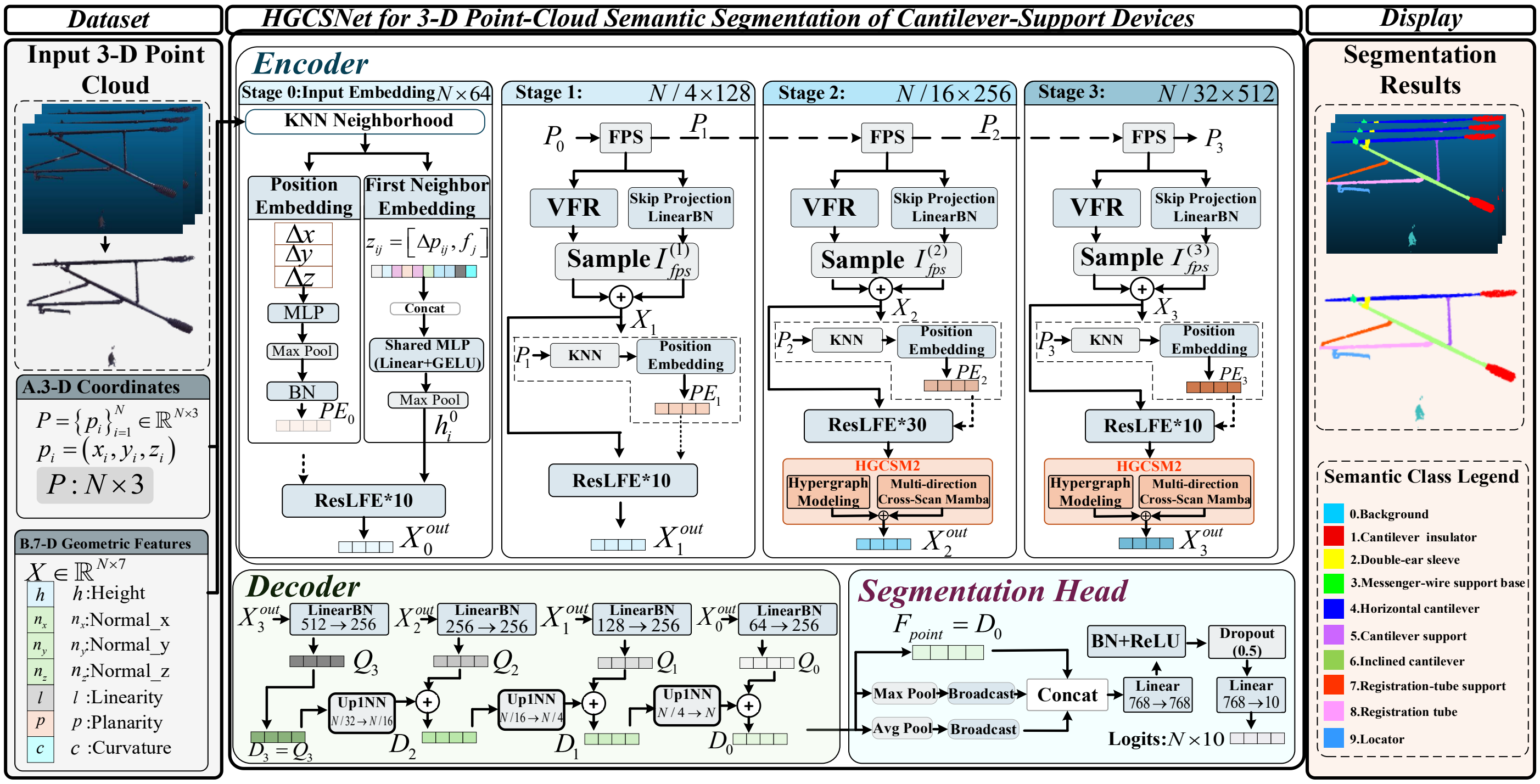

**Fig. 2.** Overall architecture of HGCSNet for 3-D point-cloud semantic segmentation. The network consists of a four-stage hierarchical encoder, a multiscale feature reconstruction decoder, and a point-wise segmentation head.

Before each local feature update, positional encoding is added to the current features, followed by local aggregation using the vector feature representation (VFR) module and point-wise FFN updating:

$$
\begin{aligned}
Z_s^{(\ell)} &= X_s^{(\ell)} + E_s, \\
V_s^{(\ell)} &= Z_s^{(\ell)} + \mathcal{D}_{s,\ell}^{VFR}\left(VFR_{s,\ell}(Z_s^{(\ell)},\mathcal{N}_s)\right), \\
X_s^{(\ell+1)} &= V_s^{(\ell)} + \mathcal{D}_{s,\ell}^{FFN}\left(FFN_{s,\ell}(V_s^{(\ell)})\right).
\end{aligned}
\tag{5}
$$

where $\ell$ denotes the local update index, and $\mathcal{D}$ represents stochastic depth, which acts as an identity mapping during inference. The FFN and VFR modules are independently parameterized without weight sharing across update layers.

The four encoder stages have 64, 128, 256, and 512 feature channels, with 10, 10, 30, and 10 ResLFE units, respectively. FPS progressively reduces the point count from 8192 to 2048, 512, and 256.

During cross-scale propagation, the FPS indices obtained from the preceding-stage coordinates are shared by the skip-projection and downsampling VFR branches. Their sampled features are added to form the next-stage input:

$$
\begin{aligned}
I_{s+1} &= FPS(P_s), \\
P_{s+1} &= Gather_{I_{s+1}}(P_s), \\
X_{s+1}^{\text{in}} &= Gather_{I_{s+1}}\left(\Pi_s(X_s)\right) \\
&\quad + Gather_{I_{s+1}}\left(VFR_s^{down}(X_s,\mathcal{N}_s)\right).
\end{aligned}
\tag{6}
$$

where $\Pi_s$ denotes the skip-projection branch, and $Gather_{I_{s+1}}(\cdot)$ extracts features according to the FPS indices. The downsampling VFR branch uses the preceding-stage neighborhood indices, whereas positional encoding independently reconstructs 24 nearest neighbors after sampling.

At Stages 2 and 3, the ResLFE outputs are further processed by HGCSM2. The Stage 2 output is forwarded to the decoder and the next-stage propagation, while the Stage 3 output is forwarded to the multiscale decoder as the final encoder representation.

## *C. Dual-Domain Hypergraph and Multi-Directional Cross-Scan Mamba-2 Modeling*

A cantilever-support device consists of horizontal cantilevers, inclined cantilevers, registration tubes, and various connecting and supporting components. These components may be spatially adjacent or intersecting, while slender components can exhibit similar local geometric patterns. Local neighborhood aggregation alone is insufficient to simultaneously capture spatial relationships among adjacent points and feature similarities among spatially distant points. To address this issue, HGCSM2 modules combining dual-domain hypergraph modeling and multi-directional Cross-Scan Mamba-2 are introduced into Stages 2 and 3 of the encoder, as illustrated in Fig. 3. The dual-domain hypergraph captures high-order relationships based on spatial proximity and feature similarity, whereas Cross-Scan Mamba-2 models long-range dependencies through six scanning directions. The resulting features are integrated through adaptive direction-weighted fusion and gated residual fusion.

Let the point coordinates and feature matrix entering HGCSM2 after ResLFE at stage $s \in 2,3$ be denoted by $P_s \in \mathbb{R}^{N_s \times 3}$ and $X_s^{\text{LFE}} \in \mathbb{R}^{N_s \times C_s}$, respectively. For an input point cloud containing 8192 points, the point numbers and feature channels at Stages 2 and 3 are $(N_2, C_2) = (512,256)$ and $(N_3, C_3) = (256,512)$, respectively. HGCSM2 preserves the input point number and feature dimension, producing $X_s^{\mathrm{out}} \in \mathbb{R}^{N_s \times C_s}$.. Its two branches receive independently normalized features:

$$\begin{aligned} F_H &= LN_H(X_s^{LFE}), \\ F_s &= LN_M(X_s^{LFE}). \end{aligned} \tag{7}$$

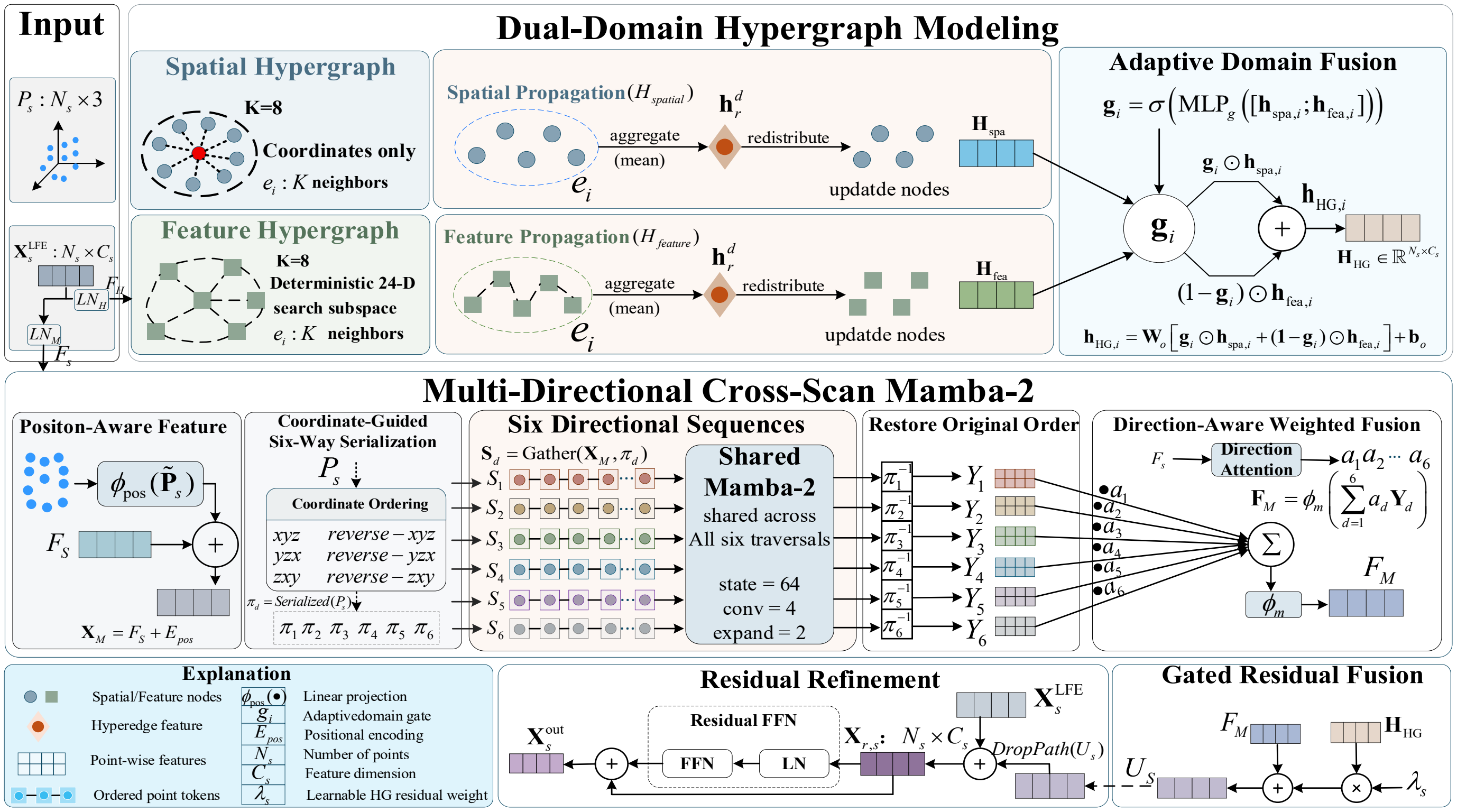

**Fig. 3.** Detailed architecture of the HGCSM2 block, comprising dual-domain hypergraph modeling, adaptive domain fusion, multi-directional Cross-Scan Mamba-2, and gated residual fusion.

The two HGCSM2 modules at Stages 2 and 3 have independent parameters.

### 1) Dual-Domain Hypergraph Construction and Feature Propagation

The spatial-domain hypergraph is constructed from the 3-D coordinates, whereas the feature-domain hypergraph is constructed by uniformly selecting 24 channels from $F_H$, followed by L2 normalization and nearest-neighbor search. Both branches use $K = 8$ nearest neighbors and chunked exact KNN search. The search is performed over the complete candidate point set, including the query point; self-distances are not masked, and the query point is not forcibly inserted into the results. Thus, each hyperedge contains the eight points returned by KNN. The selected 24 channels are used only to determine feature-domain neighborhoods, while message aggregation retains the complete $C_s$-dimensional features. The feature-domain neighbor search is non-differentiable.

For either domain $d \in spa,fea$, the features of the member nodes are first aggregated by mean pooling, followed by layer normalization, linear mapping, and GELU activation to obtain hyperedge features:

$$h_r^d = GELU\left(W_e^d LN_e^d\left(\frac{1}{|\mathcal{E}_r^d|}\sum_{j \in \mathcal{E}_r^d} f_{H,j}\right) + b_e^d\right) \tag{8}$$

The hyperedge features are then propagated to their associated nodes through mean aggregation and feature mapping:

$$h_i^d = GELU\left(W_v^d LN_v^d\left(\frac{1}{|\mathcal{C}_i^d|}\sum_{r \in \mathcal{C}_i^d} h_r^d\right) + b_v^d\right) \tag{9}$$

Here, $\mathcal{E}_r^d$ denotes the member-node set of the $r$-th hyperedge, and $\mathcal{C}_i^d$ denotes the set of hyperedges containing node $i$. The two successive mean-aggregation operations enable feature propagation across overlapping hyperedges. Both hypergraph branches independently learn their mapping parameters while preserving the feature dimension $C_s$.

The resulting node feature matrices from the spatial and feature domains are denoted by $H_{\mathrm{spa}}$ and $H_{\mathrm{fea}}$, respectively. A point-wise, channel-wise gating mechanism is adopted to fuse the two types of features. For node $i$, the gating weights are calculated as

$$g_i = \sigma\left(W_{g,2} GELU\left(W_{g,1}\begin{bmatrix} h_{spa,i} \\ h_{fea,i} \end{bmatrix} + b_{g,1}\right) + b_{g,2}\right) \tag{10}$$

The fused dual-domain hypergraph feature is obtained by

$$h_{HG,i} = W_o\left(g_i \odot h_{\mathrm{spa},i} + (1-g_i) \odot g_{fea,i}\right) + b_o \tag{11}$$

Here, $g_i \in (0,1)^{C_s}$ denotes the channel-wise gating weights, $\odot$ represents element-wise multiplication, and $\sigma$ denotes the Sigmoid function. The output projection preserves the feature dimension $C_s$.

### 2) Multi-Directional Cross-Scan Mamba-2

Since point clouds lack a canonical sequence order, coordinate-based serialization is required to organize point features into Mamba-2 input sequences. The coordinates are quantized using a grid size of $\delta = 0.04$. Based on the axis-priority orders $xyz$, $yzx$, and $zxy$, consistent traverse serialization (CTS) generates three basic scanning sequences. Reversing each sequence produces six scanning directions. Unlike simple ascending or descending coordinate sorting, CTS incorporates traversal encoding based on quantized coordinates. The six resulting serialization orders are illustrated in Fig. 4.

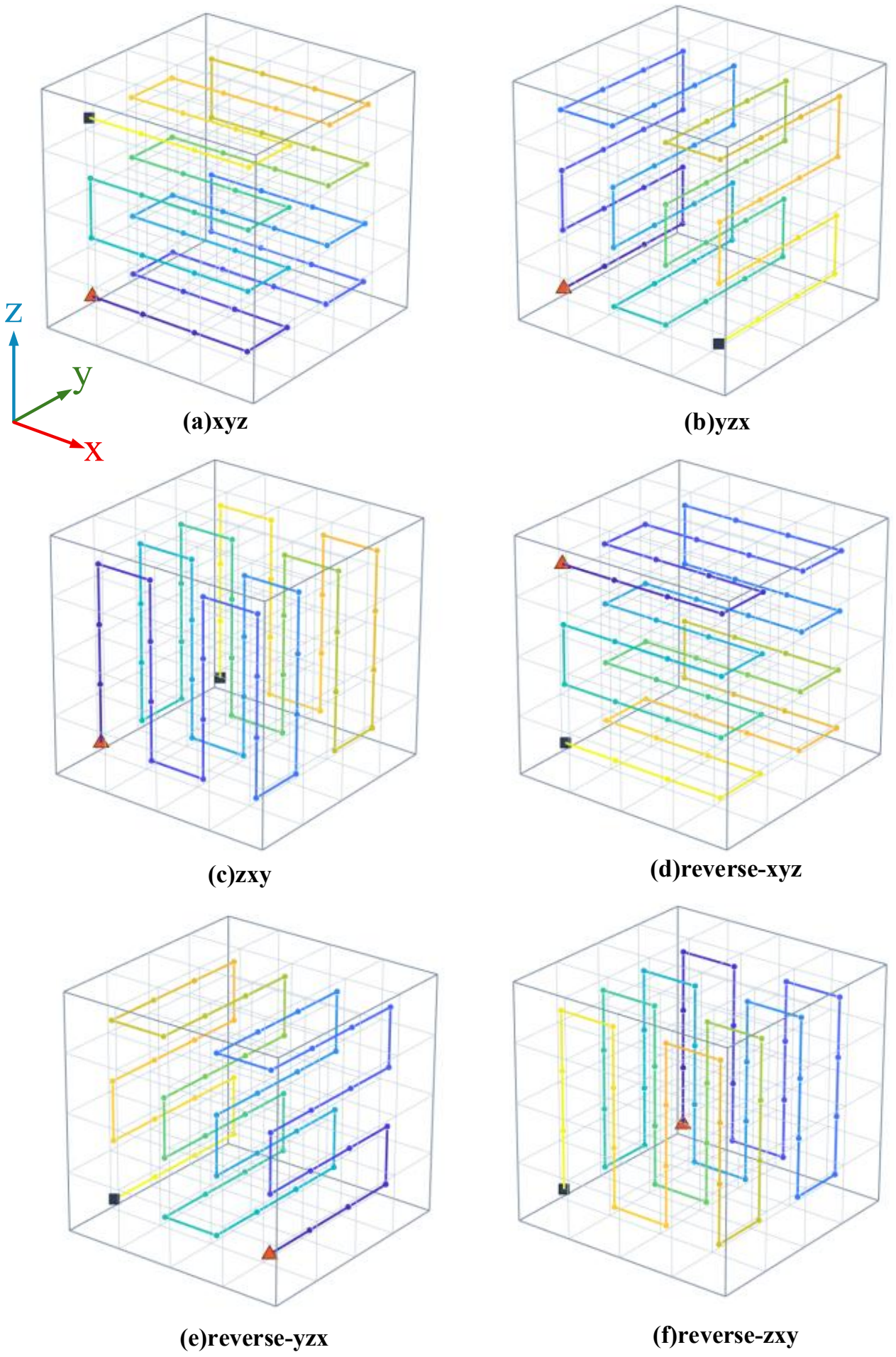

**Fig. 4.** Three-dimensional illustrations of the six coordinate-guided serialization orders used in the multi-directional Cross-Scan Mamba-2 module: xyz, yzx, and zxy, together with their respective reverse orders. ▲ represents the starting point, ■ represents the ending point.

To incorporate positional information, the coordinates at the current stage are first centered and scale-normalized:

$$p_i = \frac{p_i - \overline{p}}{max_{1 \le j \le N_s} \left\| p_j - \overline{p} \right\|_2} \tag{12}$$

The normalized coordinates are mapped through a Linear-SiLU-Linear positional mapping and added to the normalized Mamba-2 branch features:

$$E_{pos} = \phi_{pos}(P_s), X_M = F_s + E_{pos} \tag{13}$$

This coordinate-based positional encoding is independent of the neighborhood-relative positional encoding in the local feature encoder. It does not alter the correspondence between point indices and original coordinates; subsequent geometric measurements use the original point coordinates.

For each scanning direction $d$, the features are reordered according to the corresponding permutation, processed by Mamba-2, and restored to their original point order:

$$Y_d = \pi_d^{-1}\left(Mamba2\left(\pi_d(X_M)\right)\right), \qquad d = 1,\ldots,6 \tag{14}$$

The six directions correspond to $xyz$,$yzx$, and $zxy$, together with their reverse orders. All six directions share one set of Mamba-2 parameters within each stage, whereas Stages 2 and 3 use independent Mamba-2 modules. The Mamba-2 configuration uses a state dimension of 64, a local convolution kernel size of 4, and an expansion factor of 2.

The directional weights are predicted from $F_s$ through global average pooling and a two-layer MLP:

$$a = softmax\left(MLP_a\left(GAP(F_s)\right)\right) \tag{15}$$

The six directional weights are shared by all points within the same input point cloud. The multi-directional features are integrated through weighted summation followed by an output projection:

$$F_M = \phi_m\left(\sum_{d=1}^{6} a_d Y_d\right), \qquad \sum_{d=1}^{6} a_d = 1 \tag{16}$$

### 3) Gated Residual Fusion

Within HGCSM2, Mamba-2 serves as the main feature branch, while the dual-domain hypergraph serves as an auxiliary branch. Their outputs are directly fused through a learnable coefficient without additional layer normalization:

$$\begin{aligned}
& U_s = F_M + \lambda_s H_{HG}, \\
& \lambda_s = \sigma(\beta_s), \\
& \beta_s^{(0)} = \ln \frac{0.05}{1 - 0.05} \approx -2.9444, \\
& \lambda_s^{(0)} = 0.05.
\end{aligned} \tag{17}$$

Here, $\beta_s$ is a learnable scalar, and $\lambda_s$ is the residual fusion coefficient. The fusion parameters are independently learned at Stages 2 and 3, and the initial fusion coefficient is updated during training.

The fused features are further processed through residual connections:

$$X_{r,s} = X_s^{LFE} + DropPath(U_s) \tag{18}$$

$$X_s^{out} = X_{r,s} + DropPath\left(FFN\left(LN_{FFN}(X_{r,s})\right)\right) \tag{19}$$

The FFN uses a two-layer linear mapping with a hidden dimension of $2C_s$, GELU activation, and a dropout rate of 0.1, followed by an output projection to $C_s$ channels. Its configuration differs from that of the FFN in the preceding local encoder. In the current experiments, the DropPath probability is set to 0.0, making it an identity mapping.

HGCSM2 is independently applied to the ResLFE outputs of Stages 2 and 3. For an input containing 8192 points, the output feature dimensions are $512 \times 256$ and $256 \times 512$, respectively. The updated Stage-2 features are further used for cross-scale feature propagation to Stage 3, while the updated features from both stages are retained as encoder outputs and forwarded to the multi-scale decoder.

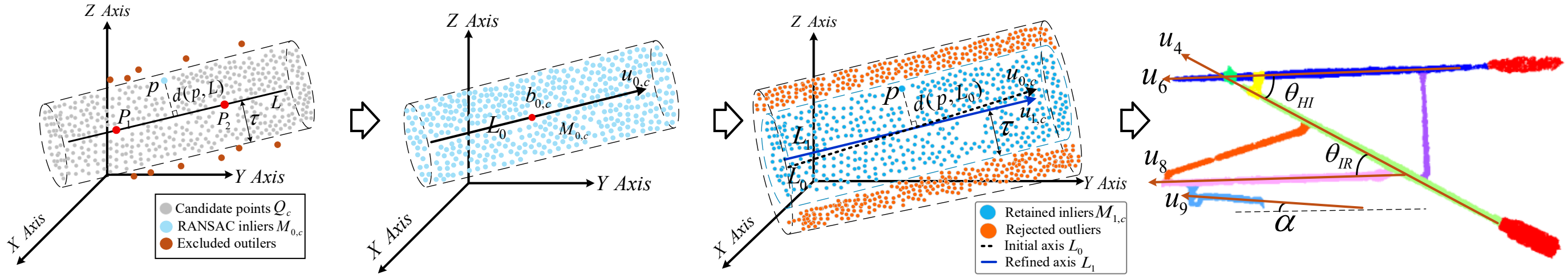

**Fig. 5.** Workflow of RANSAC-PCA-based component-axis estimation and single-step ICAR refinement for structural-angle calculation.

## *D. Multi-Scale Decoding and Full Point Cloud Inference*

The four-scale features output by the encoder are first projected to 256 dimensions using independent LinearBN modules, and the point-cloud resolution is progressively restored through nearest-neighbor upsampling. Let $X_l^{\mathrm{enc}}$ denote the encoder feature at scale $l$, where $X_0^{enc} = F_0$, $X_1^{enc} = F_1$, $X_2^{enc} = X_2^{out}$, and $X_3^{enc} = X_3^{out}$. The decoder feature is defined as

$$
\begin{aligned}
& D_3 = LinearBN_3(X_3^{enc}), \\
& D_l = LinearBN_l(X_l^{enc}) + UpNN_{l+1 \to l}(D_{l+1}), \\
& l = 2,1,0.
\end{aligned}
\tag{20}
$$

where $LinearBN_l$ denotes the feature projection module at scale $l$, mapping the input features to 256 dimensions, and $UpNN_{l+1 \to l}$ denotes nearest-neighbor interpolation-based feature upsampling. For an input block containing 8192 points, the numbers of points at the four scales are 256, 512, 2048, and 8192, respectively, with 256 feature channels at each scale.

The final decoder feature $D_0$ is augmented with global max-pooled and average-pooled features, which are broadcast and concatenated with the point-wise features. A point-wise classification head then produces class logits for the ten semantic classes.

The network is trained using a class-weighted cross-entropy loss with a label-smoothing coefficient of 0.05, implemented using PyTorch's CrossEntropyLoss. No auxiliary axis-direction loss or angle-regression loss is introduced.

For full point cloud inference, a random-coverage voting strategy is adopted. In each voting round, the original points are randomly permuted and partitioned into blocks of 8192 points. If the final block contains fewer than 8192 points, input-block padding is applied. Block predictions are mapped back to the original point indices, and duplicated points introduced by padding are excluded from valid prediction accumulation so that each original point contributes exactly one valid prediction per round. After multiple voting rounds, the logits of each original point are averaged to obtain the full-point-cloud predicted labels. Three voting rounds are used during validation and five during testing.

## *E. Component Axis Estimation and Structural-Angle Calculati-on*

The structural-angle measurement procedure is illustrated in Fig. 5. Based on the semantic predictions of HGCSNet, the original 3-D point sets of the horizontal cantilever, inclined cantilever, registration tube, and locator are extracted. For each component, RANSAC is first used to identify inliers, followed by PCA for initial axis estimation. The initial axis is then used to rescreen the original component point set, and PCA is applied once more to the updated inlier set. The same ICAR procedure is applied to all four components. Finally, the $\theta_{HI}$ and $\theta_{IR}$ angles are calculated from the corresponding component axes, while the locator inclination angle $\alpha$ is determined in the calibrated engineering coordinate system.

### 1) Component Point-Set Extraction and Initial Axis Estimation

According to the point-wise semantic predictions of HGCSNet, the original 3-D coordinates of the four target components are extracted to construct the geometric measurement point sets:

$$Q_c = \{p_i \mid \hat{y}_i = c\}, c \in \{4,6,8,9\} \tag{21}$$

where $\hat{y}_i$ denotes the predicted semantic class of point $i$, and $p_i$ represents its 3-D coordinates in the original point cloud.

For each component point set, RANSAC is used to identify inliers. At each iteration, two points are randomly selected to define a candidate line. For a line $L$ passing through point $a$ with unit direction vector $u$, the perpendicular distance from point $p$ to the line is

$$d(p,L) = \|(p-a) \times u\|_2 \tag{22}$$

The number of RANSAC iterations and the inlier distance threshold are set to 2000 and 0.05 m, respectively. The candidate line with the largest consensus set is selected. PCA is then performed on its inliers $M_{0,c}$, and the eigenvector corresponding to the largest eigenvalue of the covariance matrix is used as the initial axis direction:

$$u_{0,c} = eigvec_{max}\left(Cov(M_{0,c})\right) \tag{23}$$

$$\mathcal{M}_{0,c} = \left\{p_i \in \mathcal{Q}_c \mid d(p_i, L_c^{\mathrm{RANSAC}}) < \tau_R\right\} \tag{24}$$

where $L_c^{RANSAC}$ denotes the optimal candidate line selected by RANSAC, and $\tau_R = 0.05$. Thus, the initial axis direction is determined by PCA on the RANSAC-selected inliers rather than directly by the randomly generated candidate line.

#### 2) Inlier-Consistency Axis Refinement

To further refine the component axes, ICAR is applied once to each of C4, C6, C8, and C9, consisting of one additional inlier-screening operation followed by one PCA operation.

Let $b_{0,c}$ denote the centroid of the initial inlier set $M_{0,c}$. Using the initial PCA axis, the inliers are recalculated from the original component point set:

$$M_{1,c} = \left\{ p_i \in Q_c \mid d\left( p_i, L(b_{0,c}, u_{0,c}) \right) < \tau \right\}, c \in \{4,6,8,9\} \tag{25}$$

where $\tau = 0.05$, identical to the initial RANSAC distance threshold. PCA is then performed once more on the updated inlier set to obtain the refined axis direction:

$$u_c = eigvec_{\max}\left( Cov(M_{1,c}) \right), c \in \{4,6,8,9\} \tag{26}$$

ICAR performs only one additional screening and PCA operation without iterative repetition. At least 10 candidate points are required for axis estimation, and the initial RANSAC consensus set must contain at least six points. If no valid axis can be obtained, the corresponding measurement is marked as invalid rather than assigned a zero-degree value. The same refinement procedure is applied to all four components.

#### 3) Structural-Angle Calculation

After axis estimation and refinement, the unit direction vectors of the four components are denoted by $u_4$, $u_6$, $u_8$, and $u_9$, respectively. Considering the sign ambiguity of PCA-derived principal directions, the acute angle between two unoriented axes is defined as

$$\theta(u_i, u_j) = \frac{180}{\pi} \arccos\left( clip\left( \left| u_i^{\mathrm{T}} u_j \right|, 0, 1 \right) \right) \tag{27}$$

The refined component axis is represented as $L_{1,c} = (\boldsymbol{b}_{1,c}, \boldsymbol{u}_{1,c})$, where $\boldsymbol{b}_{1,c} = centroid(M_{1,c})$.

Accordingly, the $\theta_{HI}$ angle between the horizontal and inclined cantilevers and the $\theta_{IR}$ angle between the inclined cantilever and registration tube are calculated as

$$\theta_{HI} = \theta(u_4, u_6), \theta_{IR} = \theta(u_6, u_8) \tag{28}$$

The locator inclination angle $\alpha$ is defined as the nonnegative angle between the locator axis and the engineering horizontal plane. Since horizontal calibration is completed before geometric measurement, the engineering horizontal plane coincides with the $xy$-plane, and the $z$-axis represents the vertical direction. Therefore, $\alpha$ is calculated as

$$\alpha = \frac{180}{\pi} \operatorname{atan2}\left( \left| u_{9z} \right|, \sqrt{u_{9x}^2 + u_{9y}^2} \right) \tag{29}$$

The geometric measurement module ultimately outputs three structural parameters:

$$\Theta = \left[ \theta_{\mathrm{HI}}, \theta_{IR}, \alpha \right] \tag{30}$$

## III. EXPERIMENTS AND RESULTS

### *A. Experimental Setup*

#### 1) Dataset and Experimental Protocol

In this study, 3-D point-cloud data of railway catenary cantilever-support devices were collected along the Chengdu–Yibin railway line. Data acquisition was performed using an SPL-1500 tripod-mounted terrestrial laser scanner manufactured by SOUTH Surveying & Mapping. The scanner has a nominal measurement range of 1.5–1500 m and a maximum scanning rate of 2 million points/s. Its horizontal and vertical scanning ranges are 360° and 300°, respectively. The scanner employs a 1550-nm laser source and dual-axis tilt compensation. The acquisition setup and a representative point cloud are shown in Fig. 6.

After point-cloud preprocessing, regions of interest containing the catenary cantilever-support devices were extracted and manually annotated using CloudCompare.

The dataset contains 3000 3-D point-cloud samples covering the major rod-shaped components and their connecting regions. Each point is assigned to one of ten semantic classes: background, cantilever insulator, double-ear sleeve, messenger-wire support base, horizontal cantilever, cantilever support, inclined cantilever, registration-tube support, registration tube, and locator. The dataset is divided into 2000 training, 550 validation, and 450 test samples. Random point sampling and data augmentation are applied during training, whereas full-point-cloud inference with coverage-based voting is used for validation and testing.

The reference structural angles were obtained from 3-D point-cloud measurements acquired using the SPL-1500 terrestrial laser scanner. These reference values were used to evaluate the accuracy of the proposed structural-angle measurement method.

For structural parameter measurement, the semantic predictions of HGCSNet are used to extract the original 3-D coordinates of four target components: horizontal cantilever (C4), inclined cantilever (C6), registration tube (C8), and locator (C9). Their corresponding structural angles, including $\theta_{HI}$, $\theta_{IR}$, and the locator inclination angle $\alpha$, are calculated using the component-axis estimation method. The estimated angles are compared with the reference values to quantify measurement errors.

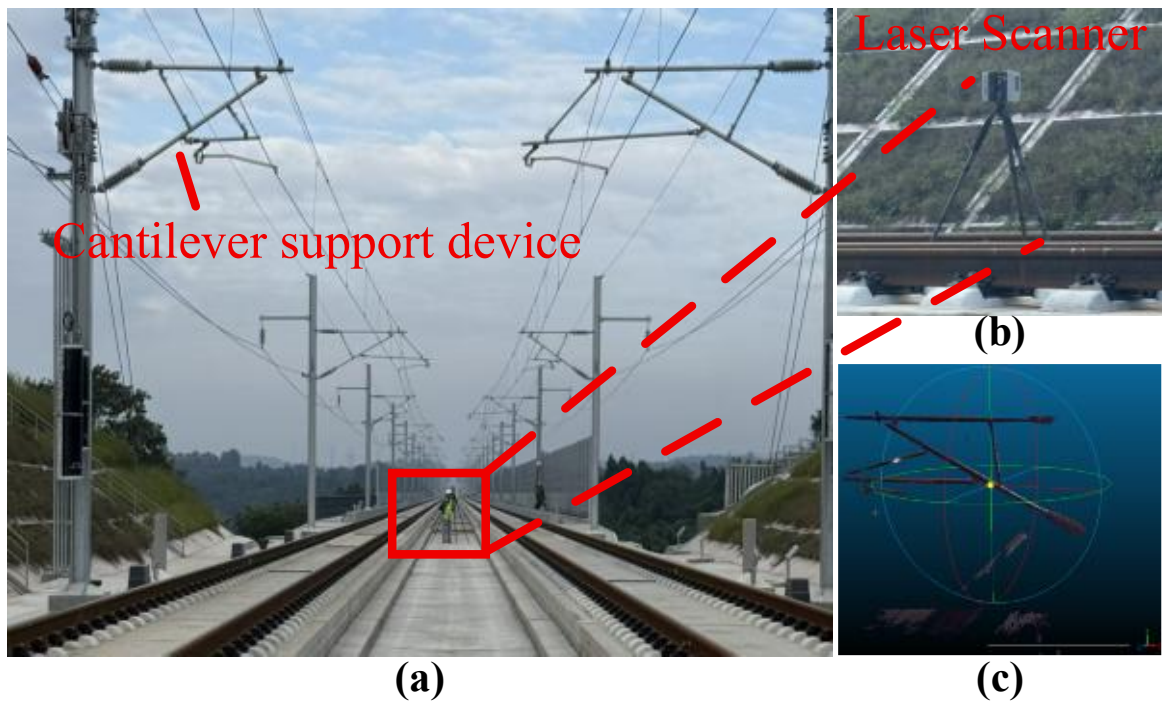

**Fig. 6.** Field data acquisition and 3-D point-cloud visualization of the cantilever-support device: (a) field acquisition site and cantilever-support device; (b) tripod-mounted SPL-1500 terrestrial laser scanner; and (c) acquired 3-D point cloud visualized in CloudCompare.

#### 2) Training and Inference Configuration

All experiments were conducted in an Ubuntu Linux environment using an NVIDIA GeForce RTX 5090 GPU, Python 3.10, PyTorch 2.7.1+cu128, and CUDA 12.8. HGCSNet and all baseline models were trained under identical configurations. The AdamW optimizer was adopted with learning-rate warm-up and decay. Random scaling, rotation about the z-axis, and coordinate jittering were applied for data augmentation.

Model checkpoints were selected based on validation mIoU. During inference, each point cloud was randomly permuted and partitioned into 8192-point blocks. Predictions were mapped back to the original point indices and aggregated through coverage-based voting. Three voting iterations were used for validation, and five were used for testing. The detailed training and inference configurations are summarized in Table I.

TABLE I.
TRAINING AND INFERENCE SETTINGS

| Parameter | Configuration |
| --- | --- |
| Training epochs | 40 |
| Batch size | 2 |
| Points per input block | 8192 |
| Samples per training file per epoch | 30 |
| Optimizer | AdamW |
| Initial learning rate | $1 \times 10^{-4}$ |
| Weight decay | 0.05 |
| Learning-rate warm-up | First 5 epochs |
| Minimum learning rate | $1 \times 10^{-5}$ |
| Random seed | 2026 |

#### 3) Evaluation Metrics

Semantic segmentation performance is evaluated using overall accuracy (OA), mean class accuracy (mAcc), and mean intersection over union (mIoU). For a dataset containing $C$ semantic classes, the numbers of true positives, false positives, and false negatives for class $c$ are denoted by $TP_c$, $FP_c$, and $FN_c$, respectively. The class-wise precision, recall, and IoU are defined as

$$\text{Precision}_c = \frac{TP_c}{TP_c + FP_c} \tag{31}$$

$$\text{Recall}_c = \frac{TP_c}{TP_c + FN_c} \tag{32}$$

$$\text{IoU}_c = \frac{TP_c}{TP_c + FP_c + FN_c} \tag{33}$$

The three overall evaluation metrics are defined as

$$\text{OA} = \frac{\sum_{c=1}^{C} TP_c}{\sum_{c=1}^{C} (TP_c + FN_c)} \tag{34}$$

$$\text{mAcc} = \frac{1}{C} \sum_{c=1}^{C} \text{Recall}_c \tag{35}$$

$$\text{mIoU} = \frac{1}{C} \sum_{c=1}^{C} \text{IoU}_c \tag{36}$$

Among these metrics, mIoU is used as the primary metric, while OA and mAcc serve as complementary metrics.

Structural parameter measurement is evaluated using the mean absolute error (MAE) and the sample standard deviation (SD) of the absolute errors. For the $i$ -th test sample and the $k$ -th structural parameter, let $\theta_{i,k}^{\text{ref}}$ denote the manually measured reference value and $\hat{\theta}_{i,k}^{(m)}$ denote the estimate obtained using method $m$, where $k \in \theta_{HI}, \theta_{IR}, \alpha$. The absolute error is defined as

$$e_{i,k}^{(m)} = \left| \hat{\theta}_{i,k}^{(m)} - \theta_{i,k}^{\text{ref}} \right| \tag{37}$$

The MAE is calculated as

$$\text{MAE}_k^{(m)} = \frac{1}{N} \sum_{i=1}^{N} e_{i,k}^{(m)} \tag{38}$$

The sample standard deviation of the absolute errors is defined as

$$\text{SD}_k^{(m)} = \sqrt{\frac{1}{N-1} \sum_{i=1}^{N} \left( e_{i,k}^{(m)} - \text{MAE}_k^{(m)} \right)^2} \tag{39}$$

Lower MAE indicates higher measurement accuracy, whereas lower SD indicates greater measurement stability across test samples. Both metrics are used to evaluate the accuracy and stability of the geometric measurement methods.

### *B. Semantic Segmentation Experiments*

#### 1) Comparison With Existing Methods

To evaluate the semantic segmentation performance of HGCSNet, four methods, including PointNet++, PointNeXt-B, Point Transformer V3 (PTv3), and Point Cloud Mamba (PCM), are compared on the same independent test set. Model checkpoints are selected based on validation performance. The results are reported in Table II.

TABLE II
SEMANTIC SEGMENTATION RESULTS OF DIFFERENT METHODS ON THE TEST SET

| Method | mIoU (%) | OA (%) | mAcc (%) |
| --- | --- | --- | --- |
| PointNet++ | 33.42 | 69.55 | 45.59 |
| PointNeXt-B | 87.44 | 95.71 | 94.21 |
| PCM | 95.82 | 97.37 | 97.17 |
| PTv3 | 96.04 | 98.21 | 98.01 |
| **Ours** | **97.69** | **99.38** | **99.03** |

HGCSNet achieves 97.69% mIoU, 99.38% OA, and 99.03% mAcc, outperforming all compared methods. Compared with PTv3, it improves mIoU, OA, and mAcc by 1.65, 1.17, and 1.02 percentage points, respectively. The corresponding improvements over PCM are 1.87, 2.01, and 1.86 percentage points.

Table III compares model complexity and median inference latency. HGCSNet contains 23.16 M parameters, fewer than PTv3 (46.19 M) and comparable to PCM (22.29 M). Its median inference latency is 46.42 ms, higher than those of the compared methods, indicating additional computational overhead and room for further inference optimization.

TABLE III
MODEL COMPLEXITY AND INFERENCE LATENCY

| Network | Parameters (M) | Median Inference Latency (ms) |
| --- | --- | --- |
| PointNet++ | 0.96 | 9.07 |
| PointNeXt-B | 3.83 | 10.15 |
| PCM | 22.29 | 33.40 |
| PTV3 | 46.19 | 33.22 |
| **Ours** | **23.16** | **46.42** |

The comparison between model complexity and inference latency reveals a trade-off between parameter efficiency and computational cost. Although HGCSNet contains approximate-ly 49.9% fewer parameters than PTv3, its median inference latency is approximately 39.7% higher. A similar trend is observed when compared with PCM, whose parameter count is close to that of HGCSNet but whose inference latency is considerably lower. These results indicate that parameter count alone does not fully characterize the computational cost of point-cloud networks. The additional operations associated with hypergraph construction, coordinate-based serialization, and multi-directional sequence processing may contribute to the runtime overhead. Therefore, further optimization of neighborhood construction and sequence processing is necessary to improve the inference efficiency of HGCSNet while preserving its segmentation accuracy.

### 2) Ablation Study on Network Configurations

To investigate the contributions of the dual-domain hypergraph (HG) and Cross-Scan Mamba-2 (CSM2) modules, DeepLA-60 is adopted as the baseline local feature encoder. Four configurations are evaluated on the validation set: the baseline, baseline with HG, baseline with CSM2, and the full HGCSNet. The results are presented in Table IV.

TABLE IV
VALIDATION RESULTS OF NETWORK ABLATIONS

| Network Configuration | mIoU (%) | C2-IoU (%) | C3-IoU (%) |
| --- | --- | --- | --- |
| Baseline | 95.47 | 84.75 | 92.71 |
| Baseline + HG | 95.63 | 85.33 | 93.26 |
| Baseline + CSM2 | 96.29 | 87.77 | 92.83 |
| **HGCSNet** | **96.61** | **89.44** | **93.63** |

As C2 and C3 contain relatively few points and exhibit lower IoUs in preliminary experiments, their class-wise IoUs are evaluated together with the overall mIoU. Both modules improve segmentation performance when introduced independently. CSM2 achieves higher overall mIoU and C2-IoU, whereas HG yields higher C3-IoU.

A closer examination of the ablation results reveals different contributions of the two modules. Compared with the baseline, introducing HG increases mIoU by only 0.16 %, while improving C2-IoU and C3-IoU by 0.58 and 0.55 %, respectively. In contrast, CSM2 produces a larger improvement in overall mIoU (+0.82 %) and C2-IoU (+3.02 %), whereas its improvement in C3-IoU is relatively limited (+0.12 %). When both modules are incorporated, the full HGCSNet achieves further gains of 0.32%, 1.67%, and 0.80 % over the CSM2-only configuration in mIoU, C2-IoU, and C3-IoU, respectively. This indicates that the two modules contribute differently to feature representation, and their combination provides more balanced improvements across the evaluated categories rather than relying on a single dominant module.

### 3) Class-Wise Segmentation Results

TABLE V
CLASS-WISE SEGMENTATION RESULTS

| Class | Component | IoU (%) | Precision(%) | Recall(%) |
| --- | --- | --- | --- | --- |
| C0 | Background | 100.00 | 100.00 | 100.00 |
| C1 | Cantilever insulator | 98.70 | 98.81 | 99.89 |
| C2 | Double-ear sleeve | 91.94 | 93.09 | 98.68 |
| C3 | Messenger wire support base | 96.50 | 97.40 | 99.05 |
| C4 | Horizontal cantilever | 98.44 | 99.32 | 99.11 |
| C5 | Cantilever support | 97.98 | 99.56 | 98.41 |
| C6 | Inclined cantilever | 97.69 | 99.33 | 98.34 |
| C7 | Registration tube support | 98.61 | 99.74 | 98.87 |
| C8 | Registration tube | 98.54 | 99.09 | 99.44 |
| C9 | Locator | 98.45 | 99.94 | 98.51 |

Table V reports the class-wise precision, recall, and IoU of HGCSNet on the test set. The mean IoU across all ten classes is 97.69%, while that across the nine foreground classes is 97.43%. C2 achieves the lowest IoU of 91.94%, indicating the difficulty of recognizing small connecting components, whereas all other classes achieve IoUs above 96%.

For the four components involved in structural parameter measurement, the IoUs of C4, C6, C8, and C9 are 98.44%, 97.69%, 98.54%, and 98.45%, respectively. The precision–recall balance further reveals differences in the remaining classification errors among semantic classes. For C2, the recall of 98.68% is considerably higher than its precision of 93.09%, suggesting that most points belonging to this class are successfully identified, although some points from other categories are incorrectly assigned to it. In contrast, C9 achieves a precision of 99.94% but a relatively lower recall of 98.51%, indicating that its predictions are highly reliable, while a small proportion of locator points remain undetected. Such differences are important for subsequent geometric estimation because false-positive points may introduce irrelevant structures into the component point sets, whereas false-negative points reduce the available geometric support. Nevertheless, These results indicate reliable semantic recognition of the target components for subsequent axis estimation and structural angle calculation.

Fig. 7 presents the precision–recall (PR) curves for the ten semantic classes. The mean of the class-wise average precision (AP) values is 99.906%. C2 and C3 have the two lowest AP values, 99.502% and 99.706%, respectively, consistent with their relatively low IoUs. The PR curves show how precision and recall vary with the confidence threshold.

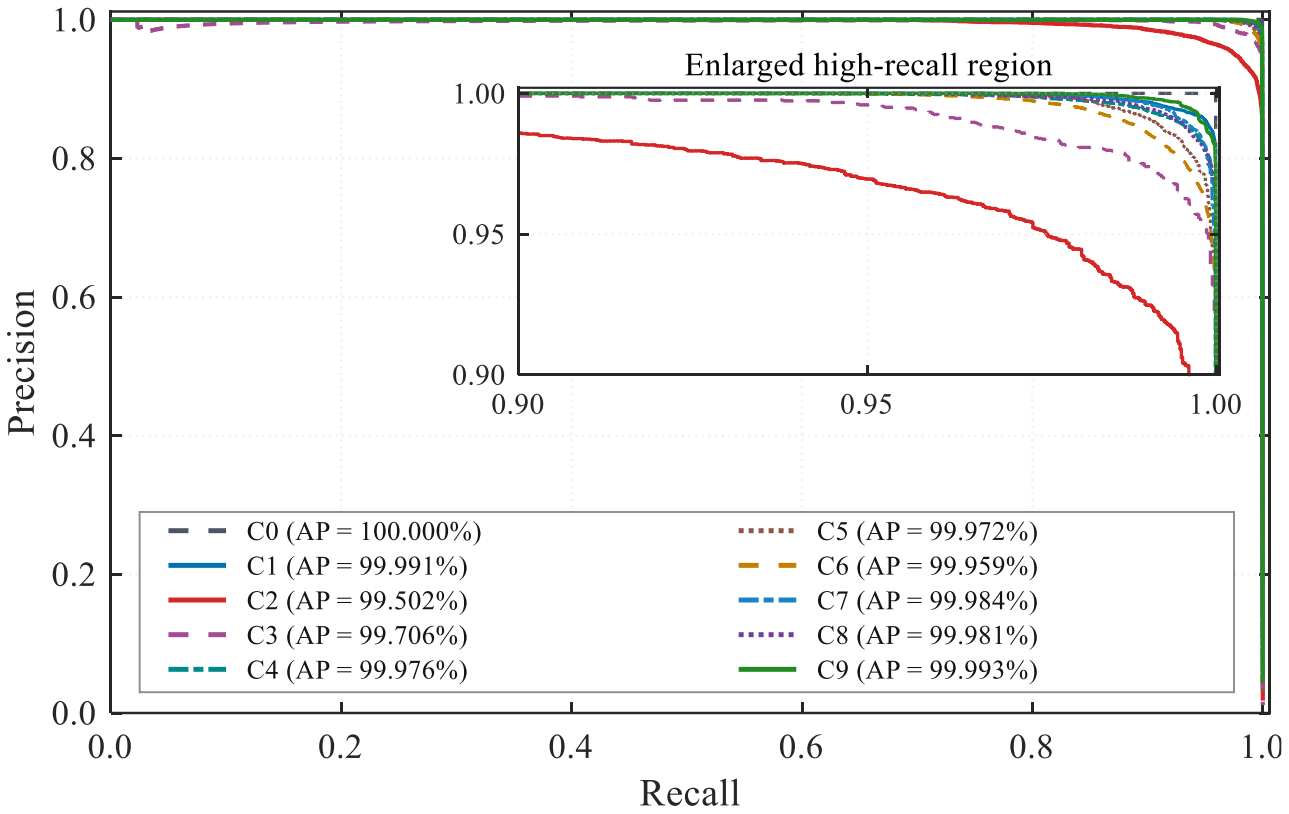

**Fig. 7.** PR curves of HGCSNet for the ten semantic classes on the test set. The inset shows an enlarged view of the high-recall region, and the AP of each class is reported in the legend.

Fig. 8 shows qualitative segmentation results on actual cantilever point clouds. HGCSNet successfully distinguishes the major components and their connecting structures, demonstrating its capability to recognize slender components and complex multi-component connection regions.

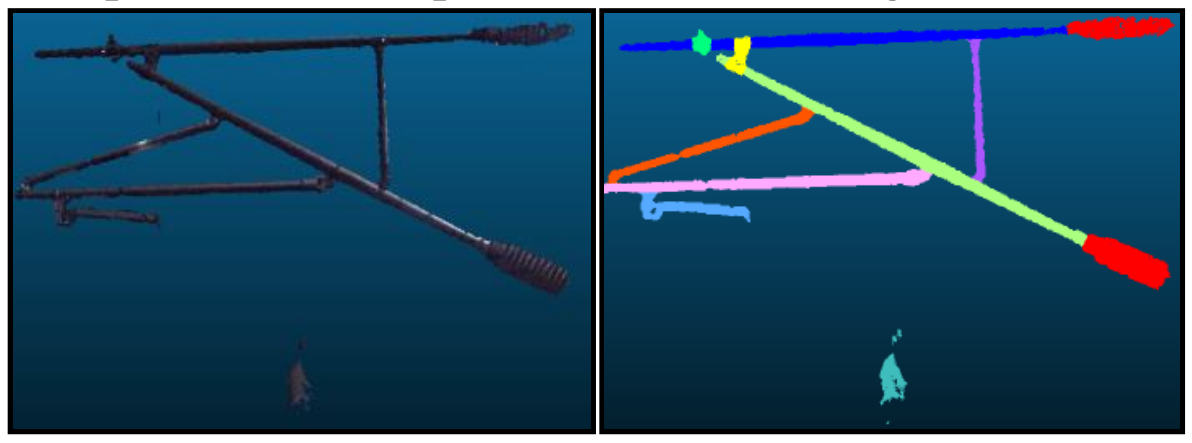

(a) (b)

**Fig. 8.** Semantic segmentation results of HGCSNet on a catenary cantilever-support device point cloud: (a) raw 3-D point cloud; (b) point-wise semantic segmentation result generated by HGCSNet.

## *C. Structural Parameter Measurement Experiments*

### 1) Comparison of Measurement Errors Among Three Geometric Estimation Methods

To evaluate the accuracy of different geometric estimation methods, three approaches are compared: full-point-set PCA, RANSAC–PCA, and RANSAC–PCA+ICAR. All methods use the semantic predictions generated by HGCSNet to extract target component point sets from the same 450 test samples. The $\theta_{HI}$, $\theta_{IR}$, and locator inclination angle $\alpha$ are calculated using a unified procedure. RANSAC uses 2000 iterations and an inlier threshold of 0.05 m. ICAR is applied to C4, C6, C8, and C9, with one additional point-screening step followed by one PCA operation for each component.

Table VI reports the MAE and SD of the three structural parameters. Compared with full-point-set PCA, RANSAC–PCA reduces the MAE of $\theta_{HI}$, $\theta_{IR}$, and $\alpha$ by 9.06%, 1.93%, and 25.33%, respectively. With ICAR refinement, the MAEs further decrease to 0.0099°, 0.0368°, and 0.0795°, corresponding to reductions of 4.77%, 0.86%, and 35.23% over RANSAC–PCA. In particular, the MAE of $\alpha$ decreases by 51.64% relative to full-point-set PCA.

TABLE VI
MAE AND SD OF STRUCTURAL ANGLE ESTIMATION

| Method | Metric | $\theta_{HI}$(°) | $\theta_{IR}$(°) | $\alpha$(°) |
| --- | --- | --- | --- | --- |
| Full-point-set PCA | MAE | 0.0114 | 0.0379 | 0.1645 |
| | SD | 0.0090 | 0.0388 | 0.1327 |
| RANSAC-PCA | MAE | 0.0104 | 0.0371 | 0.1228 |
| | SD | 0.0083 | 0.0325 | 0.1388 |
| **RANSAC-PCA+ICAR** | **MAE** | **0.0099** | **0.0368** | **0.0795** |
| | **SD** | **0.0080** | **0.0298** | **0.0907** |

**Note:** Percentage reductions reported in the text are calculated using the unrounded MAE and SD values, whereas the values in Table VI are rounded to four decimal places.

RANSAC–PCA+ICAR also achieves the lowest SDs for all three parameters: 0.0080°, 0.0298°, and 0.0907°, representing reductions of 3.87%, 8.12%, and 34.68% over RANSAC–PCA. These results demonstrate that ICAR improves both measurement accuracy and inter-sample stability, with the most substantial improvement observed for the locator inclination angle.

An additional observation can be made regarding the relationship between average accuracy and inter-sample variability. Although RANSAC–PCA reduces the MAE of all three structural parameters, its effect on error dispersion is not uniform. In particular, the SD of $\alpha$ increases from 0.1327° with full-point-set PCA to 0.1388° with RANSAC–PCA, despite the considerable reduction in MAE. This indicates that the initial consensus-based selection improves the average estimation accuracy but does not necessarily suppress the variability associated with difficult samples. After the additional consistency screening and PCA update in ICAR, the SD of $\alpha$ decreases to 0.0907°, accompanied by a further reduction in MAE. This result highlights the importance of evaluating both average error and sample-wise variability when assessing geometric estimation methods, particularly for components whose axis estimation may be sensitive to residual outliers.

### 2) Per-Sample Absolute-Error Analysis

Fig. 9 presents the per-sample absolute errors of $\theta_{HI}$, $\theta_{IR}$, and $\alpha$ across the 450 test samples, providing a complementary evaluation of the three methods beyond the aggregate metrics in Table VI.

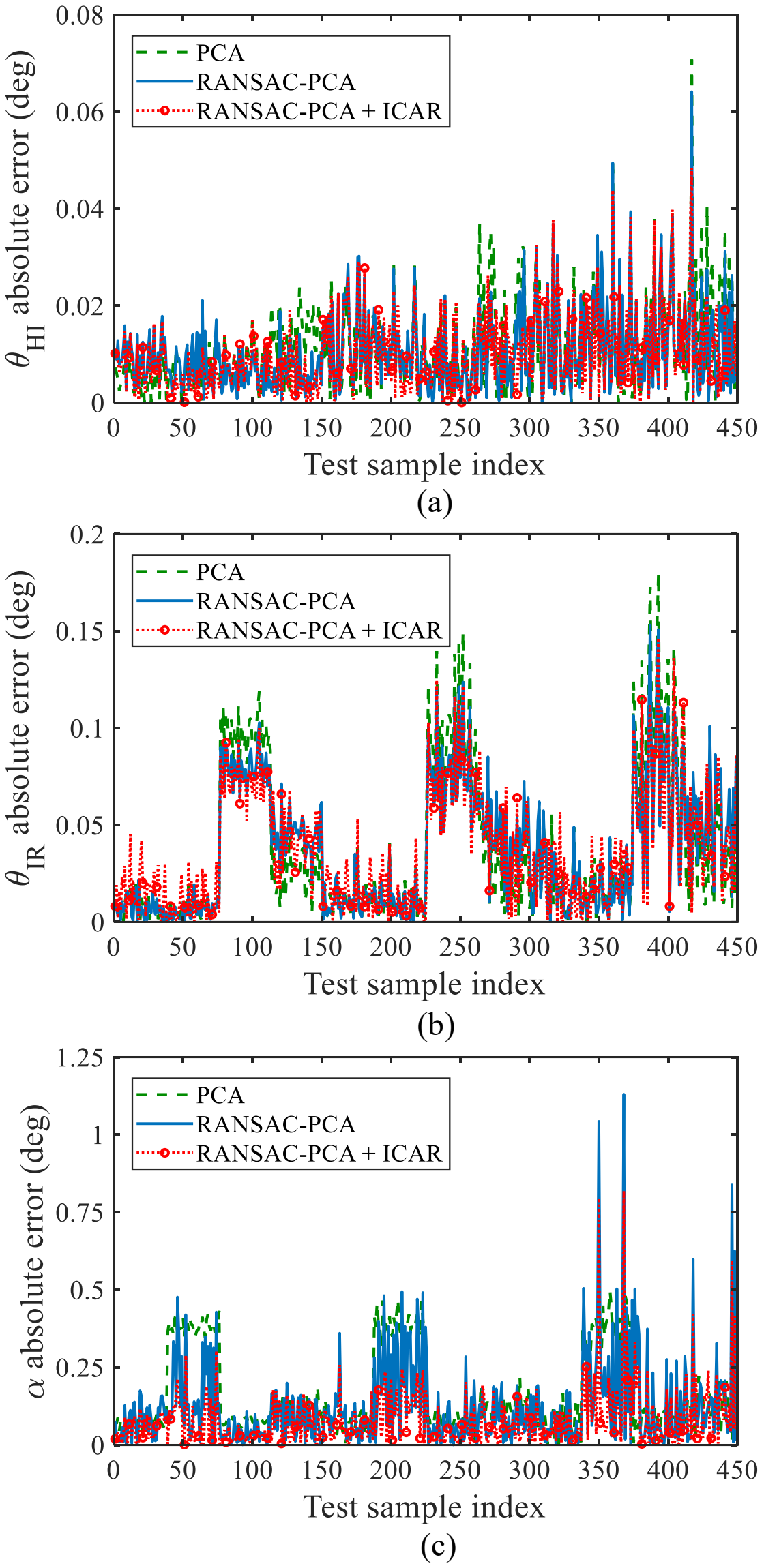

**Fig. 9.** Per-sample absolute errors of the three geometric estimation methods across 450 test samples: (a) horizontal cantilever–inclined cantilever angle; (b) inclined cantilever–registration tube angle; and (c) locator inclination angle. The three methods are PCA, RANSAC–PCA, and RANSAC–PCA+ICAR.

For $\theta_{HI}$, all three methods yield relatively small errors for most samples, with occasional localized peaks. RANSAC–PCA+ICAR exhibits lower overall errors and dispersion, indicating improved measurement accuracy and stability.

For $\theta_{IR}$, the error curves show more pronounced fluctuations and overlap in some intervals. Although RANSAC–PCA+ICAR achieves the lowest MAE and SD, its MAE improvement over RANSAC–PCA is limited to 0.86%. The reduction in SD nevertheless indicates improved inter-sample consistency.

For $\alpha$, larger error fluctuations and localized peaks are observed. RANSAC–PCA+ICAR reduces the MAE from 0.1228° to 0.0795° and the SD from 0.138804° to 0.0907°. Despite the remaining error peaks, ICAR provides substantial improvements in both average accuracy and error dispersion.

Another observation from Fig. 9 is that the estimation errors are not uniformly distributed across the test samples. Localized error peaks and partially overlapping curves can be observed for different methods, particularly in the inclined cantilever–registration tube angle and locator inclination angle. The occurrence of elevated errors across multiple methods suggests that certain test samples remain challenging regardless of the fitting strategy. Such cases may involve less favorable geometric configurations or insufficiently informative point distributions, although their individual causes cannot be determined from the current results alone. Compared with the other methods, RANSAC–PCA+ICAR generally suppresses these localized error peaks, but some residual deviations remain. This indicates that the proposed refinement improves robustness without completely eliminating sample-dependent estimation errors.

Overall, the sample-wise error distributions agree with the statistical results in Table VI, confirming the effectiveness of ICAR for all three parameters, particularly the locator inclination angle.

# IV. CONCLUSION

This paper presents an integrated 3-D point-cloud semantic segmentation and structural parameter measurement method for railway overhead contact system catenary cantilever-support devices. The proposed HGCSNet combines dual-domain hypergraph modeling and multi-directional Cross-Scan Mamba-2 to enhance feature representation. By integrating semantic segmentation with RANSAC-based component-axis estimation and ICAR, the proposed method establishes an automated pipeline from component recognition to structural angle measurement.

Experimental results show that HGCSNet achieves a test-set mIoU of 97.69%, outperforming PTv3 and PCM by 1.65 and 1.87 percentage points, respectively. For structural parameter measurement, RANSAC–PCA reduces the MAE of $\theta_{HI}$, $\theta_{IR}$, and the locator inclination angle $\alpha$ compared with full-point-set PCA. The subsequent ICAR refinement further reduces their MAEs to 0.0099°, 0.0368°, and 0.0795°, respectively. In particular, the MAE of $\alpha$ decreases by 51.64% relative to full-point-set PCA. ICAR also reduces the SD of absolute errors for all three parameters, demonstrating improvements in both measurement accuracy and inter-sample consistency.

Overall, the proposed method provides a feasible approach to automated structural parameter measurement of railway catenary cantilever-support devices by integrating semantic segmentation with RANSAC-PCA-based geometric estimation. Future work will investigate the effects of occlusion, point-cloud density variations, and acquisition-environment changes on component recognition and geometric measurement to further improve the method's adaptability under diverse operating conditions.